\documentclass[letterpaper]{article}
\usepackage{aaai2027}
\usepackage[hyphens]{url}
\usepackage{graphicx}
\usepackage{natbib}
\usepackage{caption}
\usepackage{booktabs}
\usepackage{amsmath}
\usepackage{amssymb}
\usepackage{amsthm}
\newtheorem{proposition}{Proposition}
\newcommand{\method}{WorldTriage}
\newcommand{\E}{\mathbb{E}}

\title{WorldTriage: Typed Evidence Repair for Multimodal World Models}
\author{
    Yupeng Tang
}
\affiliations{
    Georgia Institute of Technology\\
    Atlanta, Georgia, USA\\
    yupengtang@gatech.edu
}

\begin{document}
\maketitle

\begin{abstract}
A corrupted multimodal observation can distort a world model's belief and its
predicted future.  Noise, semantic conflict, delay, and staleness require
different responses, and some repairs are unsupported by available evidence.  We
introduce \method{}, a belief-conditioned inference-time repair layer for frozen
multimodal world models whose declared scope is local embedding noise and
anchored suffix conflict.  \method{} separates whether to intervene from how to
repair.  An event head uses the predictive prior and innovation to route local
noise to temporal shrinkage; a set-level head localizes a conflicting suffix and
routes it to a last-trusted estimator.  Corrected evidence is re-filtered before
rollout; low-confidence decisions and invalid anchors follow an exact identity
path.  Under a strictly causal feature protocol and across three
independently trained EPIC-KITCHENS-100 models, \method{} reduces
semantic-conflict rollout risk by 1.095 nats and improves future video/audio
R@1 by 4.36/12.23 percentage points, with every per-model video-bootstrap
interval above zero.  The gains transfer to AVE, posterior-mean belief
propagation, Transformer-encoder world models, off-grid suffix boundaries,
and simultaneous noise and conflict, and they carry over to action
anticipation.  Swapping the
type-specific estimators turns the conflict and joint gains negative,
confirming that failure-to-repair matching is essential.  \method{} thus
repairs supported corruptions at test time while leaving unsupported cases
unchanged.
\end{abstract}

\begin{links}
    \link{Code}{https://github.com/yupengtang/worldtriage}
\end{links}

\section{Introduction}

A deployed multimodal world model rarely receives neat, synchronized tuples.
Video and audio arrive as irregular events; a sensor can be noisy for one
instant, a stream can switch to evidence from the wrong state, and a correct
payload can arrive late.  Dynamic fusion methods respond by reducing the weight
of low-quality modalities \citep{zhang2023provable,cao2024predictive}.
Missing-modality methods instead recover or route around an absent input
\citep{wang2023dicmor,li2025simmlm}.  Both families leave a practical question
unresolved: what should happen when an observation is present, corrupted, and
still informative?

Deletion looks safe but is not.  It removes the corruption and every useful bit
that survived it.  Full generation has the opposite failure mode: it can
replace weak evidence with a confident hallucination.  Conservative correction
is an attractive middle ground, but only if the correction matches the
failure.  Local averaging can suppress independent noise yet smear a semantic
change.  Copying the last state can repair a foreign suffix yet erase real
motion.  Timestamp or content repair for delay or staleness needs a
synchronization or retrieval cue that the input does not carry.  A useful
policy must choose a repair that matches the observed failure and leave the
input alone when the available evidence does not support a correction.

\begin{figure*}[t]
\centering
\includegraphics[width=0.91\textwidth]{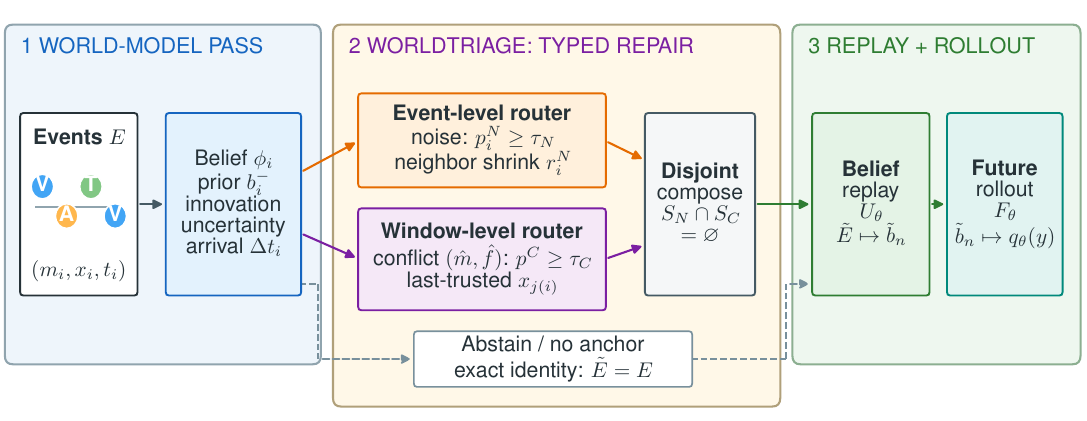}
\caption{WorldTriage repairs evidence before world-model belief replay.  The
frozen model exposes its predictive belief and innovation at each update.  Local
noise is routed to neighbor shrinkage; a window-level semantic conflict is
routed as a contiguous modality suffix to a last-trusted estimator.  The
corrected stream is re-filtered and rolled forward.  Empty routes (including
low-confidence decisions) and missing anchors take the dashed exact-identity
path.}
\label{fig:method}
\end{figure*}

We propose \method{}, a correction layer for a frozen multimodal world model,
and state its scope up front.  Local noise is an independent perturbation of
single embeddings.  Semantic conflict is a suffix of one modality that switches
to plausible content from a different state while a trusted prefix of that
modality remains; in our experiments it is produced by foreign audiovisual
payloads.  \method{} combines two granularities of evidence.  A local head
detects independent embedding noise event by event.  A window Transformer
detects semantic conflict as a set-level change, predicting its affected
modality and suffix extent.  Their high-confidence routes invoke different
conservative estimators, while all other events pass through unchanged
(Fig.~\ref{fig:method}).  Both heads are supervised with synthetic type,
modality and extent labels on training videos and read features of the model's
belief update, not only the arriving embedding, and the selected repair is
accepted only when it lowers future-rollout risk on development videos.  This
design makes four choices explicit and separately testable: predictive-state
conditioning, granularity, repair operator, and abstention.

The contribution is typed routing with conservative, type-matched operators: a
belief-conditioned repair layer that handles local noise and anchored suffix
conflict while abstaining on declared delay and stale families.  Its
risk-constrained development calibration selects from a conservative operator
bank with characterized shrinkage behavior and false-positive cost.
Experiments on EPIC-KITCHENS and AVE use a strictly causal feature protocol,
three trained instances per corpus, shared routing masks across operators,
and transfer to world models with a different observation encoder.  Appendices A to E, with proofs,
protocol details and all results, come after the references.

\section{Related Work}

\paragraph{World models and predictive representations.}
Latent world models learn a compact state for multi-step prediction or control,
from PlaNet's recurrent state-space model \citep{hafner2019planet} to DreamerV3
and TD-MPC2 \citep{hafner2025dreamerv3,hansen2024tdmpc2}.  Recent
foundation-scale models broaden the interface: GAIA-1 conditions driving
futures on video, text, and action \citep{hu2023gaia}; Genie learns latent
actions from videos \citep{bruce2024genie}; Pandora accepts language actions
\citep{xiang2024pandora}; Cosmos and VideoWorld scale physical prediction and
video-derived knowledge \citep{nvidia2025cosmos,ren2025videoworld}; and Orca
learns a shared latent from multimodal world signals \citep{orca2026}.
V-JEPA~2 instead predicts in representation space for understanding and
planning \citep{assran2025vjepa2}.  DynaLang, GEM, and AVWM explicitly
incorporate language, geometric control, or audio into imagined futures
\citep{lin2023dynalang,hassan2024gem,avwm2025}.  Closest to our setting, WISER
uses prior-posterior surprise to select, denoise or reject sensor evidence for
a world model \citep{zollicoffer2026wiser}, BYOVLA edits task-irrelevant image
regions chosen by action sensitivity before a frozen vision-language-action
policy \citep{hancock2025byovla}, and Repair Before You Fuse learns
zero-initialized residual repairs for corrupted-but-present camera and LiDAR
features inside a frozen 3D detector \citep{thai2026repair}.  \method{}
separates localization from estimation: belief-conditioned routers predict the
corruption type, modality and temporal extent, select a repair matched to that
type, and re-filter the corrected history before imagination, with
interventions calibrated on development future-prediction risk and an exact
identity path otherwise.

\paragraph{Robust multimodal fusion and sensor failure.}
Quality-aware multimodal fusion uses uncertainty or collaborative belief to
downweight low-quality inputs \citep{zhang2023provable,cao2024predictive}, while
selective fusion and MetaBEV learn masks or queries robust to sensor corruption
\citep{chen2019selective,ge2023metabev}.  Corruption studies in collaborative
and multimodal perception further show that noise, temporal misalignment, and
complete sensor loss induce distinct failures \citep{du2025rcp,liao2025sensor}.
These methods mainly change fusion weights or retrain a task network.
\method{} instead changes a selected payload before the same frozen state
transition and uses different estimators for independent noise and a
contiguous semantic switch.  Classical and recent robust filters reweight
innovations, while change-point methods accumulate evidence for regime
transitions
\citep{masreliez1977robust,duranmartin2024wolf,page1954continuous,adams2007bocpd,
wu2024changepoint}.  \method{} adapts these ideas to typed payload edits and
replay through a learned multimodal world model.

\paragraph{Missing and incomplete modalities.}
Multimodal Transformers can be highly sensitive to absent inputs
\citep{ma2022missing}.  DiCMoR reconstructs a missing distribution
\citep{wang2023dicmor}; M3L uses masked-modality teachers
\citep{maheshwari2024m3l}; modality dropout and prompt-based methods seek
robustness without sacrificing complete-input accuracy
\citep{dai2024bias,lee2023mmt,park2025prompt,zhang2025syp}; and SimMLM routes
complete and incomplete samples \citep{li2025simmlm}.  In those settings,
absence itself is observable.  \method{} addresses the complementary case in
which a plausible but foreign payload is present: it must locate the affected
subset while preserving information that survives the corruption.

\paragraph{Test-time robustness, irregular streams, and sets.}
Test-time adaptation commonly updates normalization statistics or parameters by
entropy and teacher consistency objectives
\citep{wang2021tent,niu2022eata,wang2022cotta}.  Such adaptation can depend
strongly on model selection and batch composition, and may fail or become
vulnerable under unexpected shifts \citep{zhao2023ttab,wu2023ttarisk}.
\method{} performs no online optimization: a pre-calibrated route either edits
the current stream or is exactly identity.  Its event interface builds on
models for informative missingness and irregular sampling
\citep{che2018grud,kidger2020neuralcde}; its window router uses attention over
a set \citep{lee2019settransformer} but retains time and modality labels to
predict a structured suffix.

\section{Problem Setting}
\label{sec:setting}

An irregular multimodal window is $E=\{e_i\}_{i=1}^n$, with
$e_i=(m_i,x_i,t_i)$ denoting modality, representation, and measurement time
relative to the window start, so $t_i\in[0,T]$ for a window of length $T$.  A
trained world model propagates a predictive belief
$b_i^-=F_\theta(b_{i-1},t_i-t_{i-1})$, assimilates the event as
$b_i=U_\theta(b_i^-,e_i)$, and rolls the terminal belief forward to predict
future audio and video targets $y_{k,h}$ at horizons $h\in\mathcal H$.  Its
multi-horizon risk is
\begin{equation}
 \begin{aligned}
 L(E)&=\E\Bigl[\sum_{k\in\{v,a\}}\tfrac{1}{|\mathcal H_k|}\!\sum_{h\in\mathcal H_k}
 \ell_{k,h}+\ell_{\rm aux}\Bigr],\\
 \ell_{k,h}&=-\log\frac{e^{s_{k,h}^{+}/\kappa}}{e^{s_{k,h}^{+}/\kappa}+\sum_{g\in\mathcal G_k}
 e^{s_{k,h,g}/\kappa}},
 \end{aligned}
 \label{eq:risk}
\end{equation}
where $s^{+}$ is the cosine between the normalized predicted and target
projections, $s_{\cdot,g}$ the cosine to a fixed gallery $\mathcal G_k$ of
development negatives, $\kappa=0.1$ a temperature, $\mathcal H_k$ the valid
horizons, $\ell_{\rm aux}$ half the positive-weighted binary cross-entropy of
the frozen verb and sound heads, and the expectation runs over the sampled
belief (eight paired draws).  Some observations are affected by delay, stale
content, embedding noise, or semantic conflict.  Their type and clean
representations are unavailable at test time.  A repair policy $\pi$ maps $E$
to $E^\pi$ before the same frozen belief update and latent rollout are run
again.  Its gain is
\begin{equation}
 G_\pi(E)=L(E)-L(E^\pi),
 \label{eq:gain}
\end{equation}
so positive values mean lower future-prediction risk.  We seek a deployable
policy measurable from decision-time evidence.  The policy set includes identity, allowing the
method to abstain when the available evidence does not support a repair.

\section{Typed Repair with Abstention}
\label{sec:method}

\method{} is a test-time repair layer around a trained world model's belief
update.  It does not retrain the dynamics or replace an arriving observation by
a generated one.  The corrected stream is
replayed through the frozen belief updater; when no repair is supported, the
original stream follows an exact identity path.

\subsection{A Typed Decision Space}

\method{} separates the routing decision from the estimation decision.  Given
the first-pass trace $\Phi(E)$, a router selects a type and support, while an
operator bank maps that support to corrected payloads:
\begin{equation}
 \begin{aligned}
 \pi_\gamma(E)&=R_C\!\left(R_N(E;S_N,\lambda_N);S_C,\lambda_C\right),\\
 (S_N,S_C)&=g_\gamma(\Phi(E)).
 \end{aligned}
 \label{eq:typed-policy}
\end{equation}
The supports are disjoint and either can be empty.  This decomposition prevents
a high corruption score from silently determining the intervention: the same
score cannot mean ``average neighbors'' for one temporal pattern and ``copy the
trusted prefix'' for another.

The operator bank is intentionally asymmetric (Table~\ref{tab:decision-space}).
Repair here is conditional estimation, not unique recovery of a clean value,
and each operator states the assumption that makes it a sensible estimate.
Independent noise admits a local second estimate because adjacent
same-modality events share context but not the injected perturbation.  A
foreign suffix instead violates window-level continuity; observations inside it
are mutually inconsistent as references, whereas the prefix supplies an
explicit anchor.  Delay and staleness would need a trusted clock or a retrieval
cue for current content.  Our interface supplies neither, so \method{}
represents these cases by the identity operator rather than an
under-specified imputer; this describes the operators available in the
interface, and the extension contract below states how such a cue would define
a new branch.

\begin{table}[t]
\centering
\small
\setlength{\tabcolsep}{3.5pt}
\begin{tabular}{lll}
\toprule
Failure & Estimator assumption & WorldTriage action \\
\midrule
Noise & independent local errors & neighbor shrink \\
Conflict & reliable retained prefix & last-trusted shrink \\
Delay & needs a trusted clock & identity \\
Stale & needs a current-content cue & identity \\
\bottomrule
\end{tabular}
\caption{The method's typed decision space.  Identity rows are abstention
decisions of the current operator library.}
\label{tab:decision-space}
\end{table}

The distinction is also useful under router uncertainty.  A false positive from
a soft gate can continuously suppress a valid modality, whereas \method{} must
cross a type-specific threshold and then pass an anchor check, and a false
negative simply recovers the frozen base model.  This one-sided fallback is why
calibration optimizes future-risk gain under per-family loss constraints
rather than routing accuracy alone.

\subsection{Two Granularities of Corruption}

Let $\phi_i$ denote the frozen world-model feature computed at belief update
$i$:
\begin{equation}
 \phi_i=[u_i,\,h_i^-,\,\psi(\Delta t_i),\,
 D(b_i^{\rm post},b_i^-),\,H(b_i^{\rm post})],
 \label{eq:belief-feature}
\end{equation}
where $u_i$ is the projected payload, $h_i^-$ is the deterministic predictive
state, $\psi$ a time-gap encoding, $D$ the normalized innovation and
prior-posterior divergence, and $H$ the posterior entropy.  The predictive
state lets the router distinguish an unusual observation from one that is
surprising under the model's imagined state.  An event head predicts
independent embedding noise,
\begin{equation}
 p_i^{N}=\sigma\!\left(h_N(\phi_i)\right).
 \label{eq:noise-head}
\end{equation}
Pointwise classification is inappropriate for semantic conflict: a plausible
foreign payload becomes suspicious only as part of a changed sequence.  A
set-level Transformer therefore reads the padded window
$\{(\phi_i,m_i,i)\}_{i=1}^n$ and predicts conflict presence $p^C$, the affected
modality $\hat m$, and one of four suffix fractions
$\hat f\in\{0.25,0.5,0.75,1\}$, the grid also used for training labels.  This
factorization turns a noisy sequence-labeling problem into three window-level
decisions and, with window-relative times, guarantees a contiguous repair set,
\begin{equation}
 S_C=\{i:m_i=\hat m,\;t_i\ge (1-\hat f)T\}\quad
 \text{if }p^C\ge\tau_C.
 \label{eq:conflict-route}
\end{equation}
The noise set is $S_N=\{i:p_i^N\ge\tau_N\}\setminus S_C$.  Delay, staleness,
and clean events are negatives for both heads.  Unsupported timestamp
corrections are never guessed: outside $S_N\cup S_C$, \method{} is exactly the
identity.

The factorized conflict head is trained with
\begin{equation}
 \mathcal L_C=\operatorname{BCE}(p^C,c)+c\bigl[
 \operatorname{CE}(p^m,m^\star)+\operatorname{CE}(p^f,f^\star)\bigr],
 \label{eq:router-loss}
\end{equation}
where $c$ denotes conflict presence and the modality/extent terms are masked on
nonconflict windows.  The local head uses class-balanced BCE on
independent-noise labels.  All
$\phi_i$ are detached: router training cannot alter the world model or its
representation geometry.

\subsection{Type-Matched Conservative Estimators}

Independent embedding noise is reduced by a same-modality temporal estimator.
For $i\in S_N$, let $r_i^N$ be the mean of the adjacent valid observations of
modality $m_i$ (one neighbor at a boundary).  \method{} shrinks rather than
imputes,
\begin{equation}
 \tilde x_i=(1-\lambda_N)x_i+\lambda_N r_i^N.
 \label{eq:noise-repair}
\end{equation}
For $i\in S_C$, let $j(i)$ be the most recent same-modality event before the
routed suffix.  The last-trusted estimator gives
\begin{equation}
 \tilde x_i=(1-\lambda_C)x_i+\lambda_C x_{j(i)}.
 \label{eq:conflict-repair}
\end{equation}
If no trusted anchor or temporal neighbor exists, the operator abstains.  The
two routes are disjoint, so their composition is unambiguous.  Unlike deletion
or a soft gate, the convex form retains $(1-\lambda)x_i$, so a correctly
detected but partially informative event is not erased, and every corrected
representation lies on the segment between the actual payload and an observed
contextual anchor, making the magnitude and provenance of the edit explicit.

\subsection{Belief Replay as a Causal Intervention}

Let $k=\min(S_N\cup S_C)$ be the earliest edited event.  \method{} retains the
unmodified prefix belief $b_{k-1}$ and recomputes
\begin{equation}
 \tilde b_i=U_\theta\!\left(F_\theta(\tilde b_{i-1},\Delta t_i),
                    (m_i,\tilde x_i,t_i)\right),\qquad i\ge k,
 \label{eq:replay}
\end{equation}
followed by the original latent rollout $q_\theta(y\mid\tilde b_n)$.
Replaying is essential: editing an embedding without propagating its effect
through subsequent belief updates would evaluate a representation patch, not a
world-state intervention.  Events before $k$ need not be recomputed, and rows
with empty routes reuse the first-pass rollout.

The routing information is causal at deployment.  The repair decision is
issued at the window cutoff $T$, when the first pass has exposed
$\{x_i,m_i,t_i,h_i^-,b_i^{\rm post}\}_{i\le n}$ for every feature whose
complete raw support is available by $T$; both heads and both contextual
estimators are measurable functions of this set.  Future targets, clean
payloads, corruption labels, fixed-gallery negatives, and rollout losses are
unavailable to the inference rule.  They enter only router supervision or
development calibration.  The decision is window-level reprocessing for prediction after the
cutoff, as distinct from online filtering at each event's arrival: the routers
see every event available by $T$ before any edit is made.

\begin{proposition}[exact abstention; proof in App.~A]
\label{prop:identity}
If both routes are empty, or every proposed edit lacks its declared contextual
anchor, \method{} returns $E$ exactly and hence induces the same belief and
rollout as the frozen world model.
\end{proposition}

\paragraph{Inference procedure.}
\method{} filters each window once, evaluates both heads on the detached
features, applies the convex repairs on the disjoint sets $S_N$ and $S_C$, and
replays from the earliest changed event.  No iterative search, gradient update,
test-batch statistics, or corruption-type input is required.

\paragraph{World-model interface and complexity.}
\method{} requires an event embedding, a predictive state before assimilation,
and a callable frozen update/rollout; any filtering world model such as a DreamerV3-style RSSM
exposes these quantities.  With $n$ observations, local routing and repair are
$O(n)$; the two-layer set router is $O(n^2)$; replay has the cost of at most
one additional filter pass from $k$ onward, and exact abstention requires no
second pass.  Measured latency is in App.~D.

\paragraph{Extending the type library.}
The two supported types are not a closed taxonomy.  A new branch must define a
causally observable structural signature, a support decoder, and a contextual
estimator whose required anchor is available at decision time.  If type $a$
supplies $S_a$ and $r_i^a$, it enters the same operator bank through
$\tilde x_i=(1-\lambda_a)x_i+\lambda_a r_i^a$ for $i\in S_a$, with an explicit
priority rule if supports overlap.  Its thresholds are then
calibrated jointly with existing branches, while the identity candidate and
per-family risk constraints remain unchanged.

For example, delay could become supportable if hardware exposes a trusted clock
or cross-sensor synchronization cue, and staleness if an external memory
retrieves a timestamped current payload; neither cue exists in our present
input.  An interval decoder would extend conflict beyond suffixes without
changing the world model.  Each abstention thus states what additional evidence
a future operator would need.

\subsection{Risk-Constrained Calibration}

Probability scales vary across trained instances, so a universal numerical
threshold is not a well-defined policy.  For each instance we evaluate a small,
predefined grid on disjoint development videos and maximize mean gain on noise
and conflict subject to a non-inferiority constraint for every family: the
video-bootstrap lower bound must exceed $-\epsilon$.  This rule is automated;
the independent test videos are evaluated once after calibration.  This rule
makes abstention part of policy selection rather than a post hoc claim.

More precisely, write $\gamma=(\tau_N,\tau_C,\lambda_N,\lambda_C)$ and let
$\widehat G_f(\gamma)$ be paired development risk gain for family $f$.
\method{} freezes
\begin{equation}
 \begin{aligned}
 \hat\gamma&=\arg\max_{\gamma\in\Gamma\cup\{\rm id\}}
 \tfrac12\!\left(\overline G_N(\gamma)+\overline G_C(\gamma)\right),\\
 &\text{s.t.}\ \operatorname{LB}_{0.95}[\widehat G_f(\gamma)]\ge-\epsilon
 \ \ (f\in\mathcal F),
 \end{aligned}
 \label{eq:calibration}
\end{equation}
with $\epsilon=0.02$ nats and
$\Gamma=\{0.70,0.80,0.90,0.95\}\times\{0.90,0.95,0.975,0.99\}\times\{0.25\}\times\{0.75\}$.
Here $\mathcal F$ contains all four training corruption families, including the
two declared identity families.  The constraint is therefore not a test for
whether \method{} can recognize a family label; it rejects policies whose false
routes measurably damage any development family.

The identity candidate has objective zero and satisfies every constraint
exactly, so calibration is always feasible and cannot be forced to choose an
edit.  The tolerance $\epsilon$ is a development-time risk budget, and
held-out clean-stream and identity-family outcomes are reported directly.

\subsection{Why Conservative Shrinkage Can Help}

The following local result motivates neighbor shrinkage in
Eq.~\ref{eq:noise-repair} under its stated independent-error model; the
conflict strength is selected empirically by Eq.~\ref{eq:calibration}.

\begin{proposition}[variance-optimal contextual shrinkage; proof in App.~A]
\label{prop:shrinkage}
Suppose $x=x^\star+\varepsilon$ and $r=x^\star+\eta$ are unbiased estimates of
a clean representation, their errors are independent, and
$\mathbb E\|\varepsilon\|^2=\sigma_x^2$ and
$\mathbb E\|\eta\|^2=\sigma_r^2$.  For $\tilde x=(1-\lambda)x+\lambda r$,
expected squared representation error is minimized at
\begin{equation}
 \lambda^\star=\frac{\sigma_x^2}{\sigma_x^2+\sigma_r^2},
\end{equation}
and is no larger than that of either estimator alone.
\end{proposition}

More generally, if downstream risk is $L_x$-Lipschitz
in an event representation, regret relative to clean restoration satisfies
\begin{equation}
 |L(\tilde x)-L(x^\star)|\le L_x\|\tilde x-x^\star\|.
 \label{eq:repair-regret}
\end{equation}
For a false-positive route, the induced change is bounded by
$L_x\lambda\|r-x\|$.  Conservative $\lambda$, high-confidence routing, and
development-set non-inferiority therefore control three distinct failure modes:
estimator error, routing error, and distribution-specific calibration error.

\section{Experimental Protocol}
\label{sec:setup}

\paragraph{Data and predictor.}
We use EPIC-KITCHENS-100 \citep{damen2022rescaling}: 495 training and 138
official validation videos, with V-JEPA~2 visual events, AST audio events
\citep{gong2021ast}, narration embeddings, and action segments at roughly
1\,Hz.  A 17.9M-parameter stochastic event world model maintains a
deterministic--stochastic belief, propagates it across time gaps, assimilates
modality-specific posterior experts, and rolls it forward to predict future
audio and video representations over four horizons from 16-second contexts.
We train three world-model/router instances.  Official validation videos are
deterministically split by video into development and test partitions;
overlapping windows never cross that boundary.  For corpus transfer, we
independently train the same architecture on AVE \citep{tian2018ave}, a
collection of ten-second unconstrained audio-visual event clips, deduplicated
by YouTube source ID into 3,294/401/402 disjoint train/development/test clips.  We use five-second contexts;
frozen visual and audio encoders match EPIC.  AVE labels are not inputs to
\method{} or the world model.

\paragraph{World-model and router optimization.}
The EPIC world model has a 1024-D deterministic state, 128-D stochastic state,
and 512-D shared event space.  Training combines multi-horizon contrastive
future prediction, masked cross-modal nowcasting, and auxiliary verb/sound
prediction; the repair experiments begin only after its 17.9M parameters are
frozen.  The local LayerNorm--MLP router has 406K parameters and trains for
2,000 AdamW steps.  The conflict router projects each frozen trace to 128
dimensions, applies two four-head pre-normalized Transformer layers, and
predicts presence, modality, and extent; its 615K parameters train for 1,500
steps.  The combined 1.02M parameters are 5.7\% of the world model.  The base
is already trained with delay, stale, noise, and missing-event augmentation;
\method{} operates on top of this robust recipe.  Each seed independently
trains the world model and both routers; none of the reported variation comes
from evaluating several thresholds on test.

\paragraph{Corruptions and supervision.}
At severity 3, delay shifts one modality by one second plus jitter; staleness
replaces content with a same-modality payload at least two seconds older; noise
adds Gaussian perturbations at the embedding's empirical scale; conflict
independently samples foreign payloads for the last 75\% of one modality.
Family, modality, and extent labels supervise routers only on training videos.  Delay and stale are
included as abstention negatives.  AVE uses a 50\% conflict suffix so that every clip keeps a trusted video and
audio prefix event, fixed before calibration or test evaluation.

\paragraph{Baselines and controls.}
We compare pointwise, per-event sequence, mean-score suffix, training-free
payload-cosine change-point, and payload-only window routers.  Noise-only,
conflict-only, and swapped controls give the same selected events to different
estimators.  Fixed-route controls include deletion, soft payload gating, and a
typed noise-shrink/conflict-delete hybrid.  A clean-only training control
isolates base augmentation; all test-time controls hold the world model fixed.

\paragraph{Strictly causal evaluation.}
Every test result in this paper uses one evaluation protocol.  A cached video
feature centered at $c$ covers raw frames in $[c-2,c+1.9375]$\,s and an audio
feature covers $[c-1,c+1)$\,s, so at cutoff $T$ a video feature enters the
window only if $c+2\le T$ and an audio feature only if $c+1\le T$.  Targets
start at or after $T$, and overlapping one-second video targets are excluded.
Masked and padded steps are exact state no-ops of the frozen filter.

\paragraph{Leakage controls and metrics.}
Thresholds and strengths are selected only on development videos and frozen
before test evaluation.  We sample windows in video-balanced round-robin
order and use 288 test windows spanning 67 videos per family.  Prediction risk
uses a fixed gallery of 512 future latents from development videos disjoint
from the test set (256 on AVE) and eight paired stochastic draws with common
random numbers.  For each batch, one corrupted realization and one pair of
routing masks are computed and shared by every operator, so operator controls
differ only in the payload edit.  Intervals are 95\% percentile intervals from
10,000 paired video-cluster bootstrap replicates, so they resample videos, not
overlapping windows; model-mean intervals average each window over the three
fixed models before resampling.

\paragraph{Why paired rollout risk is the selection target.}
Routing accuracy alone rewards detecting a corruption even when its surviving
content remains useful, and representation distance does not account for how
far an edit travels through later belief updates.  We therefore select policies
by the change in the frozen model's own multi-step predictive risk, and report
future retrieval separately, so lower risk must agree with observable
predictive behavior to support a claim.

\section{Results}
\label{sec:results}

\paragraph{The frozen world models are predictive before repair.}
On clean held-out EPIC windows, the three frozen world models reach mean future
video and audio R@1 of 83.89\% and 60.49\% against the 512 development
negatives, at a risk of 4.997 nats.  A 75\% conflict suffix raises risk to
7.057 nats and lowers R@1 to 72.98\% and 39.62\%, and \method{} brings conflict
risk down to 5.962 nats and R@1 back up to 77.35\% and 51.84\%.  Against
clean-only training, the augmented base improves clean video/audio R@1 from
74.71\%/52.49\% to 83.89\%/60.49\% and every tested corruption family (App.~C);
the gains of \method{} are therefore additional to robust training.

\paragraph{Calibration is a development-only selection procedure.}
The predeclared rule of Eq.~\ref{eq:calibration} chooses
$(\tau_N,\tau_C)=(0.70,0.90)$ for all three EPIC models.  A separate development grid over the repair strengths changes the
selection for two of the three models, and those frozen policies give 1.123
[0.930, 1.325] nats on conflict (App.~B).

\begin{table*}[t]
\centering
\small
\setlength{\tabcolsep}{4.6pt}
\begin{tabular}{lrrrrrrrr}
\toprule
& \multicolumn{6}{c}{Risk gain (nats) $\uparrow$} & \multicolumn{2}{c}{Conflict R@1 $\uparrow$} \\
\cmidrule(lr){2-7}\cmidrule(lr){8-9}
Payload operator on WorldTriage's routes & Clean & Delay & Stale & Noise & Conflict & Joint & Video & Audio \\
\midrule
WorldTriage & $-$0.008 & 0.000 & $-$0.016 & 0.018 & 1.095 & 0.912 & 4.36 & 12.23 \\
Conflict branch only & $-$0.008 & 0.000 & $-$0.016 & $-$0.013 & 1.094 & 0.861 & 4.35 & 12.23 \\
Shrink noise, delete conflict & $-$0.009 & $-$0.010 & $-$0.023 & $-$0.035 & 1.177 & 0.896 & 4.40 & 13.94 \\
Delete every routed event & $-$0.011 & $-$0.011 & $-$0.025 & $-$0.660 & 1.177 & 0.052 & 4.52 & 13.86 \\
Soft payload gate & 0.000 & 0.000 & 0.000 & $-$0.076 & 0.181 & $-$0.030 & 1.19 & 0.98 \\
Swapped estimators & 0.000 & 0.000 & 0.001 & 0.014 & $-$0.117 & $-$0.109 & $-$0.02 & $-$1.49 \\
\bottomrule
\end{tabular}
\caption{Held-out EPIC results under the strictly causal protocol: mean over
three independently trained world models, 288 windows from 67 test videos per
family.  Risk gain is corrupted-stream risk minus repaired-stream risk, and
R@1 gains are in percentage points.  Every row uses the same corrupted batches
and the same frozen routing masks and changes only the payload operator.
Paired 95\% intervals for every
entry and every seed are in App.~C.}
\label{tab:main}
\end{table*}

\begin{figure*}[t]
\centering
\includegraphics[width=0.98\textwidth]{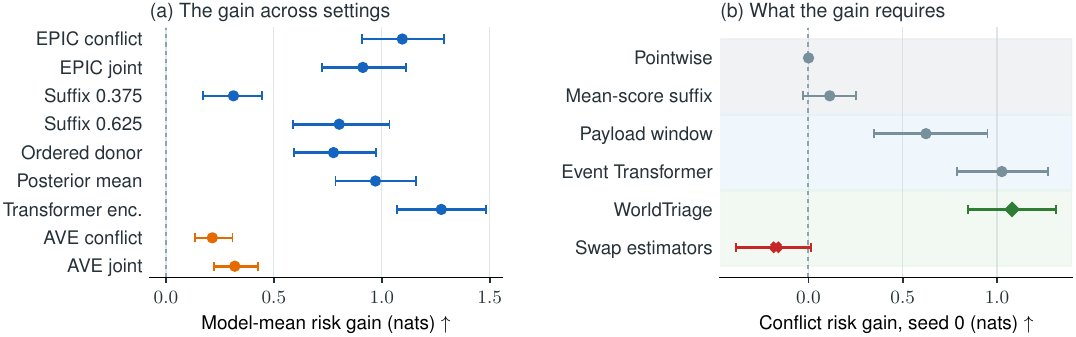}
\caption{(a) Model-mean conflict risk gain with paired 95\% video-cluster intervals across
corpora, suffix boundaries between the router's bins, an ordered foreign
segment from a real donor video, posterior-mean world models and receiver
world models with Transformer observation encoders.  (b) Frozen seed-0 router
and operator controls on identical corrupted batches isolate temporal context,
predictive-belief features, and the type-to-operator assignment.}
\label{fig:evidence}
\end{figure*}

\paragraph{Set-aware conflict repair is stable across trained instances.}
Conflict risk improves in all three runs: 1.080 [0.845, 1.314], 1.014
[0.809, 1.224], and 1.191 [0.907, 1.491] nats, with a model mean of 1.095
[0.908, 1.290].  This is not a surrogate-only gain: future video and audio R@1
improve by 4.36 [2.41, 6.27] and 12.23 [9.62, 14.86] points.  The calibrated
routers repair 18.3\% of events under conflict at 92.7\% precision and 67.0\%
recall on average.  High precision and partial recall are the intended
operating point: \method{} leaves uncertain evidence untouched rather than
maximizing corruption recall.

\paragraph{The effect transfers across corpus, belief propagation and
observation encoder.}
On independently trained AVE world models, conflict repair lowers rollout risk
by 0.215 [0.135, 0.308] nats and joint risk by 0.319 [0.222, 0.428], and video
and audio R@1 rise by 1.72 and 1.63 points.  On matched EPIC variants
propagating posterior means instead of latent samples, three independently
trained and calibrated models gain 0.970 [0.785, 1.159] nats on conflict and
0.829 [0.644, 1.014] on joint failures, with all six per-model intervals
positive.  Repaired evidence also helps world models that never produced the
routing: three independently trained models with four-layer Transformer
observation encoders and their own dynamics and readouts lower conflict risk
by 1.276 [1.069, 1.483] nats, with video and audio R@1 up 8.92 and 12.22 points
and all three intervals positive.

\paragraph{The gain holds beyond the training generator.}
Suffix fractions of 0.375 and 0.625, which the four-bin decoder cannot
represent, give 0.313 [0.171, 0.446] and 0.803 [0.587, 1.036] nats, with all six
per-model intervals positive.  When the suffix is one temporally ordered
segment from a real training-split donor video, risk falls by 0.776
[0.594, 0.971] nats on EPIC, with all three per-model intervals positive, and
by 0.466 [0.356, 0.582] on AVE.  Under five noise mechanisms absent from
training, every model-mean change stays within 0.025 nats of zero, and noise
overlapping a conflict suffix on the same modality still yields 0.435
[0.264, 0.632] nats.  Interior, disjoint and prefix conflicts change the
support topology that the suffix decoder declares; they are boundary cases of
the declared scope and are reported in App.~C.

\paragraph{Conflict needs temporal context; the world-model state adds signal.}
Figure~\ref{fig:evidence}b compares routers selected on development videos and
then frozen.  The pointwise head almost never routes plausible foreign events
(0.0006 nats on seed 0), and averaging its scores over suffixes reaches 0.113
[$-$0.027, 0.252].  A training-free payload-cosine change point with the same last-trusted
operator gains only
0.002 [$-$0.001, 0.005].  Both context-aware Transformers succeed: per-event
sequence labeling reaches 1.026 [0.788, 1.271] and the factorized window
decision 1.080 [0.845, 1.314], with higher precision (0.918 against 0.882) and
one modality-contiguous suffix by construction.  Removing predictive-belief and
innovation features from the same factorized router reduces the gain to 0.623
[0.349, 0.949], so the imagined state provides substantial additional evidence.
The operator swap keeps the selected supports fixed while changing only the
estimator; its conflict gain of $-$0.117 [$-$0.233, $-$0.008] shows that
routing alone is insufficient.

\paragraph{Calibrated abstention preserves declared identity inputs and valid
changes.}
On delay, staleness and clean streams the mean risk change is at most 0.016
nats in magnitude, while per-model edited
fractions stay at most 1.1\%, 2.7\% and 2.8\% (Table~\ref{tab:main}, App.~C).
A repair layer should also leave genuine scene changes alone, so we examine
clean audiovisual events within two seconds after annotated verb or noun
transitions.  At least 98.5\% of these 2,728 events per model remain unedited.
In the harder subset whose innovation exceeds the modality's development 75th
percentile, \method{} anchors 12 of 596, 13 of 621 and 20 of 563 events to
pre-change evidence; the corresponding window-level risk increases of 0.0040,
0.0012 and 0.0188 nats each have a paired interval that includes zero.
Adding neighbor shrinkage to conflict-only \method{} lowers risk by 0.030
[0.014, 0.048] nats on noise and 0.051 [0.030, 0.074] on joint failures, while
its effect on clean streams is 0.0002 [$-$0.0003, 0.0007].

\paragraph{Typed composition survives simultaneous failures.}
With noise and a 75\% foreign suffix on distinct modalities and no joint
training or calibration, the frozen policies improve risk by 0.912 [0.721, 1.111] nats and video/audio
R@1 by 5.39/8.30 points, and all three per-model intervals are positive.  Swapping
the two estimators instead gives $-$0.109 [$-$0.220, $-$0.008] nats.

\paragraph{Strong suppressive controls expose the operator bank.}
On conflict, \method{} and the typed shrink/delete hybrid perform alike
(difference $-$0.082 [$-$0.191, 0.026]): once the right suffix is localized,
typed, support-aware routing carries this gain.  The estimator matters where deletion discards
signal.  Deleting every routed event loses 0.660 [0.516, 0.811] nats on noise
and keeps only 0.052 nats of the joint gain, and a soft gate reaches 0.181
[0.117, 0.249] on conflict and $-$0.076 on noise.  \method{} beats the hybrid on noise by 0.053 [0.012, 0.106]
nats, and the paired difference on delay is 0.011 [$-$0.003, 0.036].  Among the
non-identity policies, only \method{} and its conflict branch keep every family
above $-$0.02 nats.

\paragraph{Repair carries over to action anticipation.}
A linear next-verb readout fit on clean training videos predicts the next action one second before it starts
from audiovisual context without narration or labels.  On
2,048 held-out examples from 67 test videos, three-model mean conflict top-1
accuracy rises from 22.51\% to 23.65\%, a gain of 1.14 [0.18, 2.10] points,
joint failures improve by 1.03 [0.33, 1.73] points, and clean accuracy stays
level (25.11\% and 25.18\%).

\section{Conclusion and Scope}

\method{} improves supported failures via typed repair and calibrated
abstention.  Its contract assumes a retained trusted prefix, development
examples from declared families, and noise or ordered suffix shifts; delay and
staleness remain identity because the interface supplies neither a trusted
clock nor a current-content cue.  Conflict-risk gains hold across corpora,
trained instances, belief propagation, observation encoders and simultaneous
failures, agree with future retrieval, and carry over to action anticipation.

\section{Acknowledgments}
This research was supported in part through research cyberinfrastructure
resources and services provided by the Partnership for an Advanced Computing
Environment (PACE) at the Georgia Institute of Technology, Atlanta, Georgia,
USA.

\bibliography{refs}

\clearpage
\setcounter{proposition}{0}
\section{Appendix Overview}
Appendix~A proves the two propositions.  Appendix~B gives the exact evaluation
protocol.  Appendix~C reports every held-out result with paired intervals:
per-seed results, all operator controls, predictive metrics, the training
control, generator shifts, suffix extents, simultaneous failures, transfer to
AVE, posterior-mean and receiver world models, action anticipation, valid
changes, diagnostic bounds and router controls.  Appendix~D lists the
architecture, optimization and latency, and Appendix~E defines every
corruption.  Unless stated otherwise, brackets are paired 95\% percentile
intervals from 10,000 video-cluster bootstrap replicates, model-mean entries
average each window over the three fixed world models before resampling
videos, and positive gains mean lower future-prediction risk.

\section{Appendix A: Proofs}

\begin{proposition}[Exact abstention]
If both routes are empty, or every proposed edit lacks its declared contextual
anchor, WorldTriage returns $E$ exactly and so induces the same beliefs and rollout
as the frozen world model.
\end{proposition}

\begin{proof}
The neighbor and last-trusted operators copy every payload outside their route
and copy a routed payload unchanged when its required anchor is absent.  The
repaired event sequence, including modalities, timestamps and order, is
identical to $E$, so $k$ in the replay equation is undefined and no
replay is issued.  Induction over the same frozen transition gives equality of
every belief state and of the terminal rollout distribution.  Masked and
padded steps are exact no-ops of the filter, so this equality also holds for
padded batches.
\end{proof}

\begin{proposition}[Variance-optimal shrinkage]
Suppose $x=x^\star+\varepsilon$ and $r=x^\star+\eta$ are unbiased estimates of a
clean representation with independent errors,
$\E\|\varepsilon\|^2=\sigma_x^2$ and $\E\|\eta\|^2=\sigma_r^2$.  Among
$\tilde x=(1-\lambda)x+\lambda r$, expected squared error is minimized by
$\lambda^\star=\sigma_x^2/(\sigma_x^2+\sigma_r^2)$ and is no larger than that of
either estimate alone.
\end{proposition}

\begin{proof}
Unbiasedness and independence make the cross term vanish, so
\begin{equation}
 \E\|\tilde x-x^\star\|^2=(1-\lambda)^2\sigma_x^2+\lambda^2\sigma_r^2.
\end{equation}
Setting the derivative $-2(1-\lambda)\sigma_x^2+2\lambda\sigma_r^2$ to zero
gives the stated optimum, and substitution gives
$\sigma_x^2\sigma_r^2/(\sigma_x^2+\sigma_r^2)\le\min(\sigma_x^2,\sigma_r^2)$.
\end{proof}

If two streams differ only in one representation and risk is
$L_x$-Lipschitz in that argument, then $|L(\tilde x)-L(x^\star)|\le
L_x\|\tilde x-x^\star\|$.  On a false-positive route $\tilde x-x=\lambda(r-x)$,
so $|L(\tilde x)-L(x)|\le L_x\lambda\|r-x\|$.  These are per-edit regret
bounds; the empirical effect of learned routes is measured in Appendix~C.

\section{Appendix B: Evaluation Protocol}

\paragraph{Video-disjoint partitions.}
We train the world models and routers on the official EPIC-KITCHENS-100
training videos.  The 138 official validation videos are hashed with seed 2027 into 69
development and 69 test videos, and all windows from a video stay in one
partition.  A deterministic round-robin sampler visits one window per video
before repeating a video.  Every family uses 288 test windows; under the
feature-availability rule below they come from 67 test videos.  AVE metadata
are deduplicated by YouTube source ID with test, then development precedence,
giving 3,294 training, 401 development and 402 test clips with disjoint
sources, and every family uses 288 distinct test clips.

\paragraph{Feature availability.}
Cached video features carry center timestamps; a clip centered at $c$ spans
$[c-2,c+1.9375]$\,s for video and $[c-1,c+1)$\,s for audio.  At cutoff $T$ a
video feature enters only if $c+2\le T$ and an audio feature only if
$c+1\le T$, so no raw sample at or after the cutoff can reach the router, the
estimators or the belief.  Prediction targets start at or after $T$, and the
one-second video target that would overlap the last admitted clip is excluded
from the valid horizons $\mathcal H_v$.  Timestamps are measured from the window
start, so the suffix boundary in the conflict route is $(1-\hat f)T$.

\paragraph{Fixed development gallery.}
In-batch negatives would make a window's risk depend on unrelated batch
members.  We sample 512 EPIC or 256 AVE future representations once from
development videos, which are disjoint from every test video, and keep them
fixed for all operators, seeds and families.

\paragraph{Risk.}
For each modality and valid horizon, the target logit and the gallery logits
are cosines between normalized projections divided by $\kappa=0.1$, and the
cross-entropy is averaged over valid horizons and summed over video and audio.
The auxiliary term is half the binary cross-entropy of the frozen verb (97
classes) and sound (44 classes) heads with positive weight 20.  The stochastic
latent is sampled as in training; corrupted and repaired passes share eight
common-random-number draws, so their difference is paired.

\paragraph{Shared corruption and routes.}
For each batch, one corrupted realization is drawn, both routes are computed
once from the first pass with a pinned random state, and every operator in a
comparison edits exactly that batch on exactly those masks.  Padded and masked
steps leave the filter state unchanged.  Operator controls differ
only in the payload edit, and paired differences between operators are
computed window by window.

\paragraph{Bootstrap.}
Intervals resample video IDs with 10,000 replicates and seed 0, which preserves
arbitrary dependence among windows from one video.  Model-mean intervals first
average each window's score over the three fixed world models and then
resample videos; per-seed intervals resample the windows of one model.

\paragraph{Development-only policy selection.}
Repair strengths $\lambda_N=0.25$ and $\lambda_C=0.75$ are fixed from the
initial development run.  For each trained instance we evaluate
$\tau_N\in\{0.70,0.80,0.90,0.95\}$ and $\tau_C\in\{0.90,0.95,0.975,0.99\}$ on
development videos.  The selector maximizes mean noise and conflict gain
subject to every training family's video-bootstrap lower bound being at least
$-0.02$ nats, with the identity policy as an always-feasible zero-gain
candidate.  It selects $(\tau_N,\tau_C)=(0.70,0.90)$ for all three EPIC seeds
and $(0.80,0.90)$, $(0.95,0.95)$ and $(0.80,0.99)$ for AVE seeds 0 to 2.  The
frozen policies are then evaluated once on the test partition; no strength,
threshold, family or seed is selected from a test result.

\begin{figure*}[t]
\centering
\includegraphics[width=0.88\textwidth]{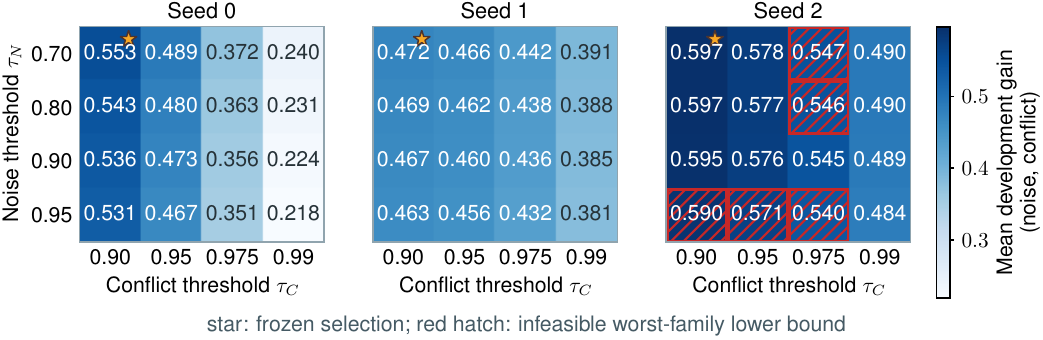}
\caption{Development-only policy selection.  Each cell is the mean development
gain on the two repaired families.  Hatching marks a candidate whose 95\% lower
bound falls below $-0.02$ nats on at least one of the four families; the star
is the selected feasible policy.  The identity policy is an additional
zero-gain candidate.  No quantity in this figure uses the test partition.}
\label{fig:calibration-grid}
\end{figure*}

\paragraph{Wider threshold and strength grids.}
Expanding the development grid to $\tau_N\in\{0.50,\dots,0.95\}$ and
$\tau_C\in\{0.80,\dots,0.99\}$ selects $(0.60,0.80)$, $(0.60,0.80)$ and
$(0.50,0.90)$, each interior in at least one coordinate, so the primary
selection is a conservative operating point within the search domain.  A
separate development-only strength grid selects
$(\lambda_N,\lambda_C)=(0.50,1)$, $(0.50,0.75)$ and $(0.25,0.75)$.
Table~\ref{tab:lambda} evaluates these frozen policies on the test partition
under the protocol above; the primary policies are retained as established by
their development protocol.

\begin{table*}[t]
\centering
\scriptsize
\setlength{\tabcolsep}{3pt}
\begin{tabular}{lrrrr}
\toprule
Family & Model mean & Seed 0 & Seed 1 & Seed 2 \\
\midrule
Clean & $-$0.010 [$-$0.019, $-$0.002] & $-$0.005 [$-$0.015, 0.003] & $-$0.002 [$-$0.005, 0.001] & $-$0.022 [$-$0.048, $-$0.002] \\
Delay & 0.000 [$-$0.002, 0.002] & $-$0.001 [$-$0.004, 0.001] & 0.000 [$-$0.002, 0.001] & 0.002 [$-$0.002, 0.008] \\
Stale & $-$0.018 [$-$0.034, $-$0.006] & $-$0.021 [$-$0.060, 0.001] & $-$0.002 [$-$0.005, 0.001] & $-$0.032 [$-$0.062, $-$0.008] \\
Noise & 0.019 [$-$0.010, 0.050] & 0.036 [$-$0.012, 0.088] & 0.024 [$-$0.021, 0.072] & $-$0.003 [$-$0.047, 0.039] \\
Conflict & 1.123 [0.930, 1.325] & 1.163 [0.903, 1.423] & 1.014 [0.809, 1.224] & 1.191 [0.907, 1.491] \\
\bottomrule
\end{tabular}
\caption{Held-out risk gain of the policies selected on the development
strength grid.}
\label{tab:lambda}
\end{table*}

\section{Appendix C: Complete Held-Out Results}

\paragraph{Per-seed results and routing.}
Table~\ref{tab:all-risk} gives each trained instance's risk gain and the
routing behavior under every family.  Precision under identity families is not
informative by itself because the intended number of edits is near zero; the
edited fraction is the relevant quantity there.

\begin{table*}[t]
\centering
\scriptsize
\setlength{\tabcolsep}{2.2pt}
\begin{tabular}{llrrrrrr}
\toprule
Seed & Quantity & Clean & Delay & Stale & Noise & Conflict & Joint \\
\midrule
0 & Risk gain & $-$0.001 [$-$0.007, 0.004] & $-$0.001 [$-$0.003, 0.001] & $-$0.015 [$-$0.046, 0.003] & 0.031 [0.003, 0.059] & 1.080 [0.845, 1.314] & 0.966 [0.705, 1.231] \\
1 & Risk gain & $-$0.001 [$-$0.004, 0.001] & 0.000 [$-$0.001, 0.001] & $-$0.001 [$-$0.004, 0.001] & 0.025 [0.003, 0.049] & 1.014 [0.809, 1.224] & 0.718 [0.512, 0.952] \\
2 & Risk gain & $-$0.022 [$-$0.048, $-$0.002] & 0.002 [$-$0.002, 0.008] & $-$0.032 [$-$0.062, $-$0.008] & $-$0.003 [$-$0.047, 0.039] & 1.191 [0.907, 1.491] & 1.053 [0.789, 1.328] \\
\midrule
0 & Edited fraction & 0.020 & 0.011 & 0.018 & 0.240 & 0.162 & 0.358 \\
1 & Edited fraction & 0.008 & 0.002 & 0.005 & 0.261 & 0.179 & 0.408 \\
2 & Edited fraction & 0.028 & 0.007 & 0.027 & 0.265 & 0.206 & 0.430 \\
\midrule
0 & Precision / recall & \multicolumn{3}{c}{n/a} & 0.969 / 0.672 & 0.918 / 0.589 & 0.981 / 0.584 \\
1 & Precision / recall & \multicolumn{3}{c}{n/a} & 0.981 / 0.738 & 0.941 / 0.667 & 0.974 / 0.661 \\
2 & Precision / recall & \multicolumn{3}{c}{n/a} & 0.951 / 0.727 & 0.923 / 0.754 & 0.969 / 0.693 \\
\bottomrule
\end{tabular}
\caption{Per-seed EPIC test results.  Edited fraction is the share of valid
events changed by WorldTriage; precision and recall are measured against the
corrupted events.}
\label{tab:all-risk}
\end{table*}

\paragraph{Operator controls.}
Table~\ref{tab:operator-controls} keeps both routers, thresholds and masks
fixed and changes only the payload operator; Table~\ref{tab:paired} reports the
paired window-level differences between WorldTriage and each control.  The soft
gate multiplies a routed payload by $1-\lambda$ with per-event probabilities,
a direct attenuation control.  The shrink/delete hybrid keeps WorldTriage's
neighbor estimator on noise routes and deletes conflict routes.  The two
shrink-on-both-routes controls apply one estimator to both supports.  Neighbor
shrinkage on both routes keeps the noise gain (0.034 nats) and loses the
conflict gain ($-$0.033), while last-trusted shrinkage on both routes keeps the
conflict gain (1.097) and loses 0.117 nats on noise, so each estimator helps
only on the failure type it is matched to.

\begin{table*}[t]
\centering
\scriptsize
\setlength{\tabcolsep}{1.6pt}
\begin{tabular}{lrrrrrr}
\toprule
Operator & Clean & Delay & Stale & Noise & Conflict & Joint \\
\midrule
WorldTriage & $-$0.008 & 0.000 & $-$0.016 & 0.018 & 1.095 & 0.912 \\
 & [$-$0.017, $-$0.001] & [$-$0.001, 0.002] & [$-$0.030, $-$0.005] & [$-$0.002, 0.038] & [0.908, 1.290] & [0.721, 1.111] \\[2pt]
Noise branch only & 0.000 & 0.000 & 0.000 & 0.031 & 0.000 & 0.059 \\
 & [0.000, 0.001] & [0.000, 0.000] & [$-$0.001, 0.000] & [0.014, 0.050] & [$-$0.001, 0.002] & [0.039, 0.079] \\[2pt]
Conflict branch only & $-$0.008 & 0.000 & $-$0.016 & $-$0.013 & 1.094 & 0.861 \\
 & [$-$0.017, $-$0.001] & [$-$0.001, 0.002] & [$-$0.030, $-$0.005] & [$-$0.026, $-$0.002] & [0.907, 1.289] & [0.669, 1.061] \\[2pt]
Shrink noise, delete conflict & $-$0.009 & $-$0.010 & $-$0.023 & $-$0.035 & 1.177 & 0.896 \\
 & [$-$0.019, 0.000] & [$-$0.035, 0.004] & [$-$0.039, $-$0.009] & [$-$0.091, 0.009] & [0.967, 1.399] & [0.667, 1.133] \\[2pt]
Delete every routed event & $-$0.011 & $-$0.011 & $-$0.025 & $-$0.660 & 1.177 & 0.052 \\
 & [$-$0.021, $-$0.002] & [$-$0.037, 0.004] & [$-$0.043, $-$0.009] & [$-$0.811, $-$0.516] & [0.963, 1.401] & [$-$0.225, 0.327] \\[2pt]
Soft payload gate & 0.000 & 0.000 & 0.000 & $-$0.076 & 0.181 & $-$0.030 \\
 & [$-$0.001, 0.000] & [$-$0.001, 0.001] & [$-$0.001, 0.000] & [$-$0.116, $-$0.039] & [0.117, 0.249] & [$-$0.101, 0.046] \\[2pt]
Neighbor shrink on both routes & 0.001 & 0.000 & 0.001 & 0.034 & $-$0.033 & $-$0.001 \\
 & [0.000, 0.002] & [0.000, 0.001] & [$-$0.001, 0.002] & [0.016, 0.053] & [$-$0.080, 0.010] & [$-$0.055, 0.049] \\[2pt]
Last-trusted shrink on both routes & $-$0.009 & 0.000 & $-$0.016 & $-$0.117 & 1.097 & 0.722 \\
 & [$-$0.017, $-$0.001] & [$-$0.002, 0.003] & [$-$0.030, $-$0.005] & [$-$0.174, $-$0.062] & [0.909, 1.292] & [0.525, 0.929] \\[2pt]
Swapped estimators & 0.000 & 0.000 & 0.001 & 0.014 & $-$0.117 & $-$0.109 \\
 & [$-$0.005, 0.005] & [$-$0.001, 0.001] & [$-$0.005, 0.006] & [$-$0.004, 0.033] & [$-$0.233, $-$0.008] & [$-$0.220, $-$0.008] \\[2pt]
\bottomrule
\end{tabular}
\caption{Model-mean EPIC risk gain of operator controls on WorldTriage's routes.}
\label{tab:operator-controls}
\end{table*}

\begin{table*}[t]
\centering
\scriptsize
\setlength{\tabcolsep}{1.6pt}
\begin{tabular}{lrrrrrr}
\toprule
WorldTriage minus & Clean & Delay & Stale & Noise & Conflict & Joint \\
\midrule
Shrink noise, delete conflict & 0.001 & 0.011 & 0.007 & 0.053 & $-$0.082 & 0.017 \\
 & [$-$0.008, 0.011] & [$-$0.003, 0.036] & [$-$0.005, 0.019] & [0.012, 0.106] & [$-$0.191, 0.026] & [$-$0.086, 0.127] \\[2pt]
Conflict branch only & 0.000 & 0.000 & 0.000 & 0.030 & 0.001 & 0.051 \\
 & [0.000, 0.001] & [0.000, 0.000] & [$-$0.001, 0.000] & [0.014, 0.048] & [$-$0.001, 0.002] & [0.030, 0.074] \\[2pt]
Noise branch only & $-$0.008 & 0.000 & $-$0.016 & $-$0.013 & 1.094 & 0.854 \\
 & [$-$0.017, $-$0.001] & [$-$0.001, 0.002] & [$-$0.030, $-$0.005] & [$-$0.028, $-$0.002] & [0.908, 1.289] & [0.663, 1.052] \\[2pt]
Swapped estimators & $-$0.008 & 0.000 & $-$0.017 & 0.003 & 1.212 & 1.021 \\
 & [$-$0.016, $-$0.001] & [$-$0.001, 0.002] & [$-$0.030, $-$0.006] & [$-$0.020, 0.028] & [1.005, 1.424] & [0.825, 1.225] \\[2pt]
\bottomrule
\end{tabular}
\caption{Paired risk difference between WorldTriage and each control on identical
batches and masks; positive favors WorldTriage.}
\label{tab:paired}
\end{table*}

\paragraph{Predictive metrics and absolute levels.}
Table~\ref{tab:predictive} reports WorldTriage's change in future retrieval and
cosine and the absolute risk and R@1 of the corrupted and repaired streams.

\begin{table*}[t]
\centering
\scriptsize
\setlength{\tabcolsep}{1.4pt}
\begin{tabular}{lrrrrrr}
\toprule
Quantity & Clean & Delay & Stale & Noise & Conflict & Joint \\
\midrule
Video R@1 (points) & $-$0.11 & 0.01 & $-$0.09 & $-$0.17 & 4.36 & 5.39 \\
 & [$-$0.27, 0.01] & [0.00, 0.03] & [$-$0.25, 0.03] & [$-$0.59, 0.23] & [2.41, 6.27] & [3.47, 7.44] \\[2pt]
Audio R@1 (points) & $-$0.07 & $-$0.01 & $-$0.08 & $-$0.12 & 12.23 & 8.30 \\
 & [$-$0.22, 0.07] & [$-$0.06, 0.02] & [$-$0.24, 0.07] & [$-$0.49, 0.25] & [9.62, 14.86] & [6.25, 10.48] \\[2pt]
Video cosine & $-$0.0001 & 0.0000 & $-$0.0001 & 0.0218 & 0.0125 & 0.0295 \\
 & [$-$0.0003, 0.0000] & [0.0000, 0.0000] & [$-$0.0003, 0.0000] & [0.0183, 0.0253] & [0.0096, 0.0153] & [0.0260, 0.0334] \\[2pt]
Audio cosine & 0.0013 & 0.0000 & 0.0017 & 0.0052 & 0.0507 & 0.0429 \\
 & [$-$0.0008, 0.0033] & [$-$0.0006, 0.0008] & [0.0000, 0.0035] & [0.0035, 0.0071] & [0.0393, 0.0631] & [0.0339, 0.0524] \\[2pt]
\midrule
Risk (nats), corrupted & 4.997 & 5.043 & 5.086 & 5.283 & 7.057 & 7.300 \\
Risk (nats), WorldTriage & 5.005 & 5.042 & 5.102 & 5.265 & 5.962 & 6.388 \\
Video R@1 (\%), corrupted & 83.89 & 83.13 & 82.84 & 82.04 & 72.98 & 68.85 \\
Video R@1 (\%), WorldTriage & 83.78 & 83.15 & 82.75 & 81.86 & 77.35 & 74.24 \\
Audio R@1 (\%), corrupted & 60.49 & 60.85 & 60.00 & 58.63 & 39.62 & 40.39 \\
Audio R@1 (\%), WorldTriage & 60.42 & 60.84 & 59.92 & 58.51 & 51.84 & 48.69 \\
\bottomrule
\end{tabular}
\caption{Model-mean EPIC predictive metrics.  The upper block is WorldTriage's gain
with intervals; the lower block gives absolute levels of the corrupted input
and of WorldTriage.}
\label{tab:predictive}
\end{table*}

\paragraph{Corruption-augmented predictor control.}
The base world models are trained with delay, stale, noise and missing-event
augmentation.  Table~\ref{tab:training-control} compares their absolute future
R@1 on clean and corrupted inputs with three otherwise matched clean-only
models.  The augmented recipe yields the stronger predictor on every input
condition: on clean inputs its future video and audio R@1 are 83.89\% and
60.49\% against 74.71\% and 52.49\%, and under delay the clean-only models fall
to 38.89\% and 36.15\% while the augmented models hold 83.13\% and 60.85\%.
WorldTriage repairs evidence for the strongest base predictor
available.  Conflict, which no augmentation covers, lowers R@1 under both
recipes.

\begin{table*}[t]
\centering
\scriptsize
\setlength{\tabcolsep}{2.4pt}
\begin{tabular}{llrrrrr}
\toprule
Training & Target & Clean & Delay & Stale & Noise & Conflict \\
\midrule
Augmented & Video & 83.89 & 83.13 & 82.84 & 82.04 & 72.98 \\
Clean-only & Video & 74.71 & 38.89 & 73.73 & 63.12 & 59.78 \\
Augmented & Audio & 60.49 & 60.85 & 60.00 & 58.63 & 39.62 \\
Clean-only & Audio & 52.49 & 36.15 & 51.67 & 44.63 & 33.11 \\
\bottomrule
\end{tabular}
\caption{Absolute future R@1 (\%) of the unrepaired input, mean over three
world models per training recipe.}
\label{tab:training-control}
\end{table*}

\paragraph{Generator shifts.}
Table~\ref{tab:ood-stress} freezes the routers and policies and changes the
corruption generator.  Laplace, Student-$t$ and sparse-impulse noise are
variance-matched to the training noise; quantization and contiguous channel
dropout change the distortion mechanism.  The ordered donor segment replaces
the suffix with one temporally ordered segment from a single training-split
donor video, whose source IDs are disjoint from the test targets, instead of
independently sampled foreign events.  Interior, disjoint and prefix conflict
change the support topology that the suffix decoder declares and are
reported as boundary cases of the declared scope; interval supports fit the
same extension contract as a new decoder.  Under the five noise mechanisms
every model-mean change stays within 0.025 nats of zero, so the noise branch
leaves unfamiliar noise to the frozen model.  Noise overlapping a conflict
suffix on the same modality yields 0.435 [0.264, 0.632] nats, the ordered donor
segment 0.776 [0.594, 0.971] and a gradual foreign mixture 0.166
[0.111, 0.222], each with all three per-model intervals positive.

\begin{table*}[t]
\centering
\scriptsize
\setlength{\tabcolsep}{1.8pt}
\begin{tabular}{lrrrrr}
\toprule
Generator & Risk gain & Video R@1 & Audio R@1 & WorldTriage minus hybrid & Positive seeds \\
\midrule
Laplace noise & 0.024 [$-$0.002, 0.051] & 0.16 [$-$0.34, 0.68] & 0.26 [$-$0.13, 0.66] & 0.028 [0.002, 0.060] & 0/3 \\
Student-$t$ noise & 0.000 [$-$0.024, 0.024] & $-$0.15 [$-$0.52, 0.21] & 0.32 [$-$0.08, 0.74] & 0.027 [$-$0.008, 0.060] & 0/3 \\
Sparse impulse noise & 0.007 [$-$0.024, 0.033] & $-$0.02 [$-$0.47, 0.40] & $-$0.03 [$-$0.38, 0.33] & 0.026 [$-$0.010, 0.061] & 0/3 \\
Quantization & $-$0.001 [$-$0.010, 0.008] & $-$0.07 [$-$0.21, 0.08] & $-$0.03 [$-$0.16, 0.10] & 0.011 [$-$0.002, 0.025] & 0/3 \\
Contiguous channel dropout & $-$0.012 [$-$0.023, $-$0.003] & $-$0.18 [$-$0.34, $-$0.04] & $-$0.20 [$-$0.39, $-$0.03] & 0.006 [$-$0.008, 0.021] & 0/3 \\
Same-modality noise + suffix & 0.435 [0.264, 0.632] & 2.10 [1.00, 3.32] & 5.75 [3.73, 7.98] & $-$0.159 [$-$0.267, $-$0.055] & 3/3 \\
\midrule
Ordered donor segment & 0.776 [0.594, 0.971] & 5.53 [3.60, 7.55] & 5.79 [3.91, 7.85] & $-$0.019 [$-$0.089, 0.050] & 3/3 \\
Gradual foreign mixture & 0.166 [0.111, 0.222] & 0.28 [$-$0.23, 0.78] & 2.16 [1.22, 3.13] & $-$0.064 [$-$0.122, $-$0.004] & 3/3 \\
Interior interval & $-$0.152 [$-$0.240, $-$0.066] & $-$0.70 [$-$1.49, 0.10] & $-$1.26 [$-$2.38, $-$0.13] & $-$0.272 [$-$0.452, $-$0.098] & 0/3 \\
Disjoint intervals & $-$0.049 [$-$0.141, 0.046] & 0.14 [$-$0.70, 1.01] & 0.22 [$-$0.81, 1.22] & $-$0.226 [$-$0.443, $-$0.006] & 0/3 \\
Prefix & $-$0.138 [$-$0.212, $-$0.073] & $-$1.07 [$-$1.85, $-$0.33] & $-$1.29 [$-$2.06, $-$0.64] & 0.109 [$-$0.040, 0.265] & 0/3 \\
\bottomrule
\end{tabular}
\caption{Frozen-policy generator shifts on EPIC (model mean).  No family in
this table enters router training or policy selection.  Positive seeds counts
per-model risk intervals above zero.}
\label{tab:ood-stress}
\end{table*}

\paragraph{Suffix extents and change points between bins.}
Table~\ref{tab:conflict-extent} applies the severity-3 policies, unchanged, to
shorter suffixes and to the off-grid fractions 0.375 and 0.625, which the
four-bin extent decoder cannot represent.

\begin{table*}[t]
\centering
\scriptsize
\setlength{\tabcolsep}{2pt}
\begin{tabular}{lrrrr}
\toprule
Suffix & Risk gain & Video R@1 & Audio R@1 & Positive seeds \\
\midrule
25\% suffix & 0.323 [0.240, 0.412] & 0.09 [$-$0.45, 0.65] & 4.82 [3.02, 6.75] & 3/3 \\
50\% suffix & 0.965 [0.768, 1.165] & 3.64 [2.25, 5.12] & 10.27 [7.46, 13.21] & 3/3 \\
75\% suffix (primary) & 1.095 [0.908, 1.290] & 4.36 [2.41, 6.27] & 12.23 [9.62, 14.86] & 3/3 \\
0.375 suffix (off grid) & 0.313 [0.171, 0.446] & 0.97 [$-$0.41, 2.27] & 3.67 [1.92, 5.47] & 3/3 \\
0.625 suffix (off grid) & 0.803 [0.587, 1.036] & 3.62 [2.05, 5.32] & 8.06 [5.44, 10.91] & 3/3 \\
\bottomrule
\end{tabular}
\caption{Frozen-policy transfer across conflict extents (model mean).  R@1
gains are percentage points.}
\label{tab:conflict-extent}
\end{table*}

\paragraph{Simultaneous failures.}
Table~\ref{tab:joint-composition} places independent noise and a 75\% foreign
suffix on distinct modalities of every window, without joint training or
calibration.

\begin{table*}[t]
\centering
\scriptsize
\setlength{\tabcolsep}{1.2pt}
\begin{tabular}{lrrr}
\toprule
Operator & Risk gain & Video R@1 & Audio R@1 \\
\midrule
WorldTriage & 0.912 [0.721, 1.111] & 5.39 [3.47, 7.44] & 8.30 [6.25, 10.48] \\
Conflict branch only & 0.861 [0.669, 1.061] & 5.09 [3.22, 7.10] & 7.47 [5.42, 9.63] \\
Noise branch only & 0.059 [0.039, 0.079] & 0.45 [0.07, 0.83] & 0.85 [0.47, 1.27] \\
Shrink noise, delete conflict & 0.896 [0.667, 1.133] & 5.11 [3.02, 7.26] & 9.04 [6.52, 11.67] \\
Swapped estimators & $-$0.109 [$-$0.220, $-$0.008] & $-$0.80 [$-$1.85, 0.24] & $-$0.86 [$-$2.54, 0.60] \\
\bottomrule
\end{tabular}
\caption{Simultaneous noise and conflict on EPIC (model mean).}
\label{tab:joint-composition}
\end{table*}

\paragraph{AVE, posterior-mean and receiver world models.}
Table~\ref{tab:ave} reports the AVE replication, Table~\ref{tab:meanprop} three
EPIC world models that propagate posterior means instead of sampled latents,
with their own routers and development calibration, and
Table~\ref{tab:receivers} three receiver world models with four-layer
Transformer observation encoders and their own dynamics and readouts, which
receive WorldTriage's repaired payloads with checkpoints and policies frozen.
The model-mean conflict gains are 0.215 nats on AVE, 0.970 for the
posterior-mean models and 1.276 for the receiver models.

\begin{table*}[t]
\centering
\scriptsize
\setlength{\tabcolsep}{2pt}
\begin{tabular}{lrrrr}
\toprule
Family & Model mean & Seed 0 & Seed 1 & Seed 2 \\
\midrule
Clean & $-$0.005 [$-$0.014, 0.002] & $-$0.012 [$-$0.037, 0.002] & 0.001 [$-$0.001, 0.005] & $-$0.003 [$-$0.014, 0.008] \\
Delay & 0.001 [$-$0.002, 0.005] & $-$0.001 [$-$0.002, 0.001] & 0.001 [$-$0.001, 0.003] & 0.003 [$-$0.004, 0.015] \\
Stale & $-$0.002 [$-$0.010, 0.003] & $-$0.010 [$-$0.031, 0.003] & 0.002 [0.000, 0.005] & 0.001 [$-$0.004, 0.009] \\
Noise & $-$0.009 [$-$0.019, 0.000] & $-$0.003 [$-$0.026, 0.020] & $-$0.009 [$-$0.027, 0.003] & $-$0.015 [$-$0.033, $-$0.001] \\
Conflict & 0.215 [0.135, 0.308] & 0.211 [0.098, 0.347] & 0.438 [0.268, 0.632] & $-$0.005 [$-$0.018, 0.010] \\
Joint & 0.319 [0.222, 0.428] & 0.425 [0.264, 0.604] & 0.518 [0.347, 0.713] & 0.014 [$-$0.028, 0.068] \\
\midrule
Ordered donor & 0.466 [0.356, 0.582] & 0.615 [0.420, 0.840] & 0.787 [0.562, 1.029] & $-$0.006 [$-$0.021, 0.010] \\
\bottomrule
\end{tabular}
\caption{AVE test risk gain with 256 development negatives and a 50\% conflict
suffix.  Intervals resample clips.}
\label{tab:ave}
\end{table*}

\begin{table*}[t]
\centering
\scriptsize
\setlength{\tabcolsep}{2pt}
\begin{tabular}{lrrrr}
\toprule
Family & Model mean & Seed 0 & Seed 1 & Seed 2 \\
\midrule
Clean & $-$0.024 [$-$0.049, $-$0.006] & $-$0.032 [$-$0.076, 0.000] & $-$0.013 [$-$0.033, 0.001] & $-$0.026 [$-$0.061, 0.001] \\
Delay & $-$0.009 [$-$0.022, 0.002] & $-$0.002 [$-$0.014, 0.011] & $-$0.003 [$-$0.008, 0.000] & $-$0.020 [$-$0.057, 0.007] \\
Stale & $-$0.009 [$-$0.025, 0.004] & $-$0.006 [$-$0.029, 0.013] & $-$0.006 [$-$0.019, 0.001] & $-$0.015 [$-$0.053, 0.015] \\
Noise & 0.034 [0.000, 0.063] & 0.047 [$-$0.021, 0.114] & 0.043 [0.013, 0.074] & 0.011 [$-$0.030, 0.047] \\
Conflict & 0.970 [0.785, 1.159] & 0.942 [0.689, 1.206] & 0.620 [0.412, 0.841] & 1.350 [1.050, 1.651] \\
Joint & 0.829 [0.644, 1.014] & 0.706 [0.471, 0.950] & 0.498 [0.305, 0.701] & 1.282 [1.023, 1.537] \\
\bottomrule
\end{tabular}
\caption{Posterior-mean world models on EPIC.}
\label{tab:meanprop}
\end{table*}

\begin{table*}[t]
\centering
\scriptsize
\setlength{\tabcolsep}{2pt}
\begin{tabular}{lrrrr}
\toprule
Family & Model mean & Seed 0 & Seed 1 & Seed 2 \\
\midrule
Clean & $-$0.025 [$-$0.047, $-$0.009] & 0.000 [$-$0.012, 0.013] & $-$0.003 [$-$0.014, 0.004] & $-$0.072 [$-$0.133, $-$0.025] \\
Noise & $-$0.007 [$-$0.032, 0.017] & $-$0.004 [$-$0.041, 0.029] & $-$0.021 [$-$0.051, 0.006] & 0.004 [$-$0.058, 0.055] \\
Conflict & 1.276 [1.069, 1.483] & 1.195 [0.966, 1.416] & 1.213 [0.987, 1.437] & 1.418 [1.120, 1.733] \\
Joint & 0.939 [0.745, 1.138] & 0.967 [0.714, 1.231] & 0.707 [0.499, 0.921] & 1.143 [0.841, 1.448] \\
\bottomrule
\end{tabular}
\caption{Receiver world models with Transformer observation encoders on EPIC.}
\label{tab:receivers}
\end{table*}

\paragraph{Action anticipation.}
A linear next-verb readout is fit on 8,192 clean training examples from 474
videos, and its regularization is selected on 2,048 clean development examples
from 67 videos.  Audiovisual inputs exclude narration and action labels, and
the 16-second context ends one second before the next action.
Table~\ref{tab:anticipation} reports top-1 accuracy on 2,048 held-out examples
from 67 test videos, averaged over the three world models; a class-prior
baseline fit on the training videos reaches 18.02\%.

\begin{table*}[t]
\centering
\scriptsize
\setlength{\tabcolsep}{2.5pt}
\begin{tabular}{lrrr}
\toprule
Family & Corrupted & WorldTriage & Gain (points) \\
\midrule
Clean & 25.11 & 25.18 & 0.07 [$-$0.05, 0.19] \\
Noise & 24.59 & 24.53 & $-$0.07 [$-$0.40, 0.29] \\
Conflict & 22.51 & 23.65 & 1.14 [0.18, 2.10] \\
Joint & 21.19 & 22.22 & 1.03 [0.33, 1.73] \\
\bottomrule
\end{tabular}
\caption{Next-verb top-1 accuracy (\%).}
\label{tab:anticipation}
\end{table*}

\paragraph{Valid changes.}
We select clean audiovisual events within two seconds after an annotated verb
or noun transition and count how often WorldTriage edits them; in the
high-innovation subset an event's innovation exceeds the modality-specific
75th percentile on development videos.  Of the 2,728 such events per model,
99.27\%, 99.38\% and 98.53\% remain unedited.  In the high-innovation subset
of 596, 621 and 563 events, WorldTriage edits 12, 13 and 21 events, of which
12, 13 and 20 are anchored to evidence from before the change.  The paired
window-level risk gains on this subset are $-$0.0040 [$-$0.0118, 0.0017],
$-$0.0012 [$-$0.0055, 0.0028] and $-$0.0188 [$-$0.0572, 0.0086] nats.

\paragraph{Diagnostic bounds.}
Table~\ref{tab:oracle} uses test-only corruption labels and, for restoration,
the pre-corruption timestamps and payloads.  Neither control is deployable.
Restoration re-sorts events by clean time with a deterministic modality tie
break and keeps a hidden clean copy of every marked event that a delay pushed
out of the window.  Clean restoration reaches 2.060 [1.791, 2.338] nats on
conflict against WorldTriage's 1.095, which leaves room for stronger
estimators.  Label deletion reaches 1.575 on conflict but loses 1.703, 0.492
and 1.422 nats on delay, staleness and noise, because it discards the signal
that survives in those events.

\begin{table*}[t]
\centering
\scriptsize
\setlength{\tabcolsep}{0.9pt}
\begin{tabular}{lrrr}
\toprule
Family & WorldTriage & Clean restore & Label delete \\
\midrule
Delay & 0.000 [$-$0.001, 0.002] & 0.047 [0.009, 0.085] & $-$1.703 [$-$1.985, $-$1.428] \\
Stale & $-$0.016 [$-$0.030, $-$0.005] & 0.089 [0.047, 0.137] & $-$0.492 [$-$0.608, $-$0.381] \\
Noise & 0.018 [$-$0.002, 0.038] & 0.285 [0.218, 0.360] & $-$1.422 [$-$1.700, $-$1.150] \\
Conflict & 1.095 [0.908, 1.290] & 2.060 [1.791, 2.338] & 1.575 [1.307, 1.864] \\
\bottomrule
\end{tabular}
\caption{Test-only diagnostic controls on EPIC (model mean).}
\label{tab:oracle}
\end{table*}

\paragraph{Router controls.}
Table~\ref{tab:routers} replaces WorldTriage's window router while keeping the noise
head, the last-trusted operator and the evaluation fixed.  Each control is
selected on development videos by the same rule and then frozen.  The
pointwise head scores events independently; the mean-score decoder averages
its scores over candidate suffixes; the per-event Transformer labels every
event with temporal context; the payload-only router has WorldTriage's
architecture but reads only payload and modality features.  The training-free
change point lists the anchor-valid suffix boundaries of each modality, scores
the cosine distance between prefix and suffix centroids and routes the
highest-scoring boundary to the last-trusted estimator; its three
development selectors choose identity, 0.70 and 0.90.  Its model-mean gain is 0.002
[$-$0.001, 0.005] nats on suffix conflict and $-$0.003 [$-$0.007, 0.000] on the
ordered donor (Table~\ref{tab:changepoint}): a plausible foreign suffix does not
stand out by centroid distance, and locating it takes the learned window
router.

\begin{table*}[t]
\centering
\scriptsize
\setlength{\tabcolsep}{2pt}
\begin{tabular}{lrrrrr}
\toprule
Conflict router (seed 0) & Conflict gain & Noise gain & Edited & Precision & Recall \\
\midrule
Pointwise event head & 0.001 [$-$0.001, 0.002] & 0.044 [0.020, 0.069] & 0.003 & 0.036 & 0.000 \\
Mean-score suffix decoder & 0.113 [$-$0.027, 0.252] & 0.029 [0.001, 0.059] & 0.053 & 0.813 & 0.171 \\
Payload-only window router & 0.623 [0.349, 0.949] & 0.044 [0.020, 0.069] & 0.139 & 0.926 & 0.509 \\
Per-event Transformer & 1.026 [0.788, 1.271] & 0.015 [$-$0.007, 0.036] & 0.212 & 0.882 & 0.741 \\
WorldTriage window router & 1.080 [0.845, 1.314] & 0.031 [0.003, 0.059] & 0.162 & 0.918 & 0.589 \\
\bottomrule
\end{tabular}
\caption{Router controls on identical seed-0 batches.  Routing statistics are
for the conflict family.}
\label{tab:routers}
\end{table*}

\begin{table*}[t]
\centering
\scriptsize
\setlength{\tabcolsep}{1.2pt}
\begin{tabular}{lrrrr}
\toprule
Family & Mean & Seed 0 & Seed 1 & Seed 2 \\
\midrule
Suffix conflict & 0.002 [$-$0.001, 0.005] & 0.000 [0.000, 0.000] & 0.004 [$-$0.004, 0.011] & 0.002 [0.000, 0.008] \\
Ordered donor & $-$0.003 [$-$0.007, 0.000] & 0.000 [0.000, 0.000] & $-$0.010 [$-$0.022, 0.000] & 0.000 [0.000, 0.000] \\
\bottomrule
\end{tabular}
\caption{Training-free change-point control (risk gain).}
\label{tab:changepoint}
\end{table*}

\section{Appendix D: Implementation and Latency}

The frozen event world model has 17.9M parameters, hidden size 1024,
stochastic-state size 128 and shared event dimension 512.  It consumes V-JEPA~2
video embeddings (1024-D), AST audio embeddings (768-D) and MiniLM narration
embeddings (384-D), and predicts four horizons with fixed-gallery contrastive
retrieval and masked cross-modal nowcasting.

At each belief update, WorldTriage reads the projected payload, the deterministic
predictive state, a time-gap encoding, the normalized innovation, the
prior-posterior symmetric divergence and the posterior entropy.  Action tokens
remain part of belief filtering but are removed when traces are aligned to the
observation-only repair axis.  The local noise router is a LayerNorm-MLP with
hidden size 256 and 406,088 parameters, trained for 2,000 AdamW steps
(learning rate $3\times10^{-4}$, batch 96) with minibatch class-balanced binary
cross-entropy; only its noise logit is used by WorldTriage.  The conflict router
projects filter features to 128 dimensions, adds modality and position
embeddings and applies two pre-normalized Transformer encoder layers with four
heads.  Mean-pooled tokens feed presence, three-way modality and four-way
extent heads.  It has 614,734 parameters and trains for 1,500 AdamW steps
(learning rate $2\times10^{-4}$, batch 64) with positive weight 3 on presence;
modality and extent losses apply only to conflict windows.  Together the
routers add 1.02M parameters (5.7\% of the world model), and the world model
receives no router gradients.

Experiments use Python 3.11.15, PyTorch 2.13.0 with CUDA 12.6, NumPy 2.4.4,
pandas 3.0.3 and OmegaConf 2.3.1 on Red Hat Enterprise Linux 9.6.  On an
NVIDIA H100 80GB under the evaluation protocol of Appendix~B, batch-24
end-to-end prediction takes $109.9\pm0.3$\,ms without WorldTriage and
$289.5\pm0.6$\,ms with routing, repair and re-filtering (30 repetitions after
five warmups), a factor of 2.64.  This direct implementation re-filters the
whole batch; reusing first-pass predictions for abstained rows would remove
that share of the cost.

\section{Appendix E: Corruption Definitions and Scope}

For a 16-second EPIC window at severity 3, delay shifts every event of one
random modality by one second plus 0.1-second Gaussian jitter and drops
arrivals beyond the window.  Stale content replaces a modality event with its
nearest payload at least two seconds older while keeping the arrival time.
Noise adds a Gaussian perturbation whose scale equals the embedding's
empirical standard deviation.  Conflict replaces the last 75\% of one
modality with independently sampled same-modality payloads from other videos;
severities 1 and 2 use 25\% and 50\%, and AVE uses 50\% so that every clip
keeps a trusted prefix.  Joint failures apply noise to one modality and
conflict to another; the same-modality variant applies both to one modality.
These generators give known support and severity for training labels and
paired evaluation, and Appendix~C reports how the frozen policies behave when
the generator, the corpus and the receiving model change.

The operator library covers representation-space noise and anchored suffix
conflict.  Delay and staleness are assigned the identity operator because the
interface supplies neither a trusted clock nor a current-content retrieval
cue.  The extension contract in the main paper states what an additional
branch must supply: a causally observable signature, a support decoder and an
estimator whose anchor is available at decision time.  An interval decoder
would extend conflict to interior supports, and a trusted clock or a
timestamped memory would define delay and staleness branches in the same
form.

\end{document}